\documentclass{article}
\usepackage{microtype,graphicx,booktabs}
\usepackage{hyperref}

\usepackage[preprint]{icml2027}
\usepackage{amsmath,amssymb,mathtools}
\usepackage{tikz}
\IfFileExists{flushend.sty}{\usepackage{flushend}}{}
\usetikzlibrary{arrows.meta,calc,positioning}
\usepackage[capitalize,noabbrev]{cleveref}
\hypersetup{hidelinks,
pdftitle={ERIO: A Closed-Loop Sensorimotor Architecture for Embodied Intelligence},
  pdfauthor={Ruoyu Zhang},pdfsubject={Research preprint on robot learning in simulation}}
\newcommand{\pii}{\ensuremath{\pi_{0.5}}}

\newcommand{\PP}{\mathcal P}

\icmltitlerunning{ERIO --- A Closed-Loop Sensorimotor Architecture}
\title{ERIO: A Closed-Loop Sensorimotor Architecture for Embodied Intelligence}
\author{Ruoyu Zhang\\University of British Columbia\\\texttt{zhangruoy@outlook.com}}
\date{}
\makeatletter
\ifdefined\icml@noticeprintedtrue
  \icml@noticeprintedtrue
  \renewcommand{\maketitle}{%
\twocolumn[
\icmltitle{\texorpdfstring{ERIO\\A Closed-Loop Sensorimotor Architecture for Embodied Intelligence}{ERIO: A Closed-Loop Sensorimotor Architecture for Embodied Intelligence}}
\begin{icmlauthorlist}
  \icmlauthor{Ruoyu Zhang}{}\par
  \vspace{2pt}
  {\small University of British Columbia\par
  \href{mailto:zhangruoy@outlook.com}{zhangruoy@outlook.com}\par}
\end{icmlauthorlist}
\icmlkeywords{Embodied Responses Informed by Observation, embodied intelligence, closed-loop control, sensorimotor learning, robot manipulation, spatial grounding, imitation learning}
\vskip 0.22in
]%
  }
\fi
\makeatother
\begin{document}
\raggedbottom
\setlength{\textfloatsep}{13pt plus 1pt minus 2pt}
\setlength{\dbltextfloatsep}{14pt plus 2pt minus 2pt}
\setlength{\parskip}{1.6pt plus 0.4pt minus 0.5pt}
\maketitle
\definecolor{navy}{HTML}{285A92}
\definecolor{teal}{HTML}{C06A21}
\definecolor{ochre}{HTML}{4C4C4C}
\definecolor{ink}{HTML}{161616}
\definecolor{gridc}{HTML}{DEDEDE}
\begin{abstract}
When we reach back for a dropped cup, our movement reverses while our purpose stays the same. How should a robot decide what to revise and what to preserve? We propose ERIO (Embodied Responses Informed by Observation), a \textbf{closed-loop sensorimotor architecture} for embodied intelligence. Pretrained models supply visual and linguistic knowledge. We train the \textbf{119-million-parameter decision core from scratch} on simulated robot experience. Within one Transformer, the controller can use recent motion and fingertip forces to guide the hand, while the object and destination maps depend only on current images and words. ERIO forecasts eight commands, executes one and looks again. A slower decision governs the passage from one goal to the next. Across 1,902 matched episodes per policy, ERIO scores higher than \pii{}, DM0.5 and MolmoAct2 on unseen task compositions, transfer to new scenes, ordered progress on long instructions and sustained success under perturbations. On long instructions, ERIO sustains the first two goals in order on 80 of 350 starts, compared with none for the baselines. Only two trials end in full success. The clearest recovery advantage appears in the target displacement test. ERIO succeeds on 51.8\% of scheduled trials, compared with at most 36.0\% for any baseline.
\end{abstract}
\section{Introduction}
The remarkable thing about reaching for a cup is how much of the movement we can change without changing our minds. Slide the cup to the left and the hand follows. Make its surface slippery and the fingers tighten. If the cup falls, the arm that was carrying it away from the table turns back. A single intention can call for movements in opposite directions.

\begin{figure}[t]
\centering
\includegraphics[width=\linewidth,alt={The gripper rises without the soup can after it is displaced. The hand returns to the table and lifts the can on a second attempt.}]{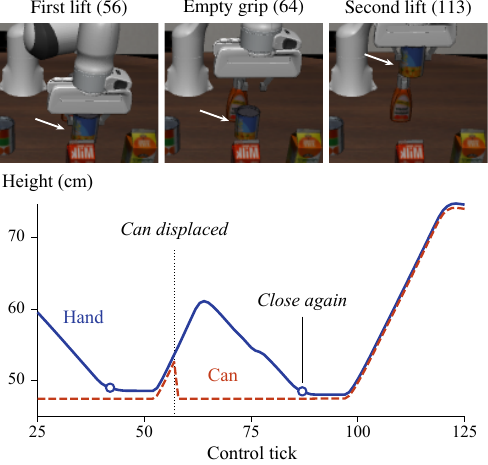}
\caption{\textbf{One goal, two reaches.} Arrows mark the soup can. Numbers in parentheses give control ticks. At tick 57 the simulator returns it to the table while the hand keeps rising. Circles mark closure commands at ticks 42 and 87. Both items reach the basket by tick 320.}
\label{fig:can}
\end{figure}
\begin{figure*}[t]
\centering
\includegraphics[width=\linewidth,alt={Images and words feed perception. The controller also reads body history and previous estimates. Object and destination maps guide each motor command. A second decision updates the active clause every fourth tick.}]{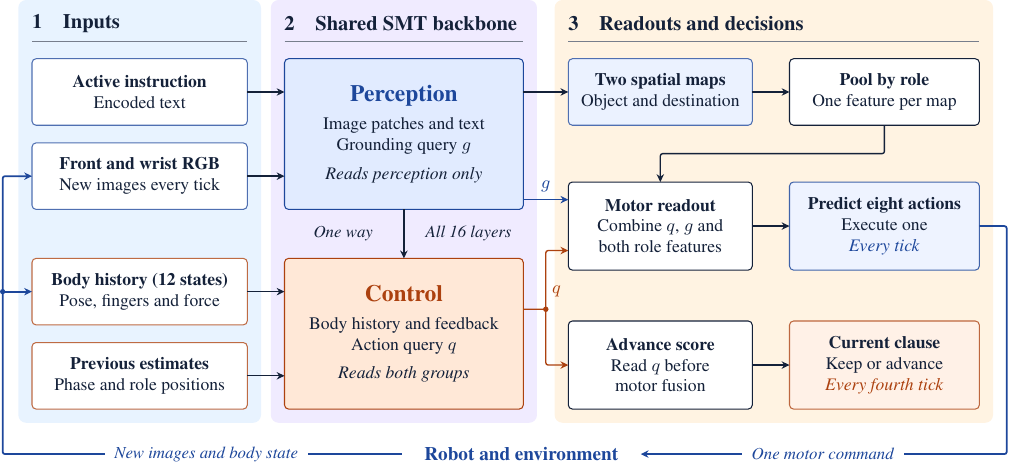}
\caption{\textbf{ERIO's Sensorimotor Transformer (SMT).} In all 16 layers, control reads perception. Body history can change the next action while leaving both spatial maps unchanged for fixed images and text. At each tick, ERIO combines overlapping forecasts, executes one command and observes the result. The outer loop brings back new images and body measurements. The phase and role estimates come from the previous forward pass.}
\label{fig:network}
\end{figure*}

People are selective about what they correct. When we point at a narrow target, an error across its width matters more than the same error along its length. The goal shapes how we use visual feedback \citep{prablanc1992,knill2011}. Optimal feedback control relates the need for correction to the cost of an error \citep{todorov2002}. As the fingers close, forces at the fingertips tell us how securely we hold the object \citep{johansson1984grip}. What should persist through all these changes, and what should the next observation be allowed to overturn?

\Cref{fig:can} shows the question arising in a robot. The instruction is to put the alphabet soup and the tomato sauce in a basket. The robot picks up the soup. As the hand rises, the simulator removes the can from its grasp and puts it back on the table, to one side of where it stood. For several ticks the hand keeps rising. The history of the hand still describes a lift. The can is already back on the table.

\paragraph{Where should the body enter the computation?}
Many vision-language-action models inherit the network that interprets images and text. OpenVLA extends such a network to predict robot commands \citep{kim2024openvla}. The $\pi_0$ family couples it to an expert for continuous action \citep{black2024pi0,intelligence2025pi05}. This inheritance gives a robot a rich understanding of objects and requests. Once the hand is moving, which parts of that network should have access to what the hand has just done?

A wrist turn reveals an edge. Closing the fingers reveals resistance. Each movement changes what the robot can sense.

We propose ERIO, a dedicated sensorimotor architecture for embodied intelligence. Its computational core is organized around the continuous interaction between perception, bodily state, motor decisions, and physical feedback. Pretrained models provide visual and linguistic knowledge, while the sensorimotor backbone learns from robot experience how to turn that knowledge into action.

\textbf{We train the 119-million-parameter decision core from random initialization} in simulation. At its center, a sixteen-layer \emph{Sensorimotor Transformer} shares weights between perception and control while giving each access to different evidence (\cref{fig:network}).

Return to the soup can. As the fingers obscure it, the controller can use wrist motion and fingertip forces to decide whether to lift. When the can reappears on the table, the same movement history could bias the robot toward looking for it in the hand. ERIO lets the controller remember the lift while keeping that history out of both spatial maps for fixed images and active words. \emph{Seeing tells the robot where to act. Touch tells it what happened upon contact. Feedback tells it how to act next.}

\paragraph{Who writes the next context?}
GPT builds an argument one token at a time \citep{brown2020gpt}. Each new word becomes part of the evidence for choosing the next. When GPT writes \emph{the fingers closed around the cup}, the grasp is part of the story. A robot that has just issued the command to close its fingers still has to find out whether it has a cup to lift.

\emph{In embodied intelligence, the robot and the world write the next context together.} We take the interval from one observation to the next as the unit of generation. ERIO forecasts eight commands, executes one, and looks again. It makes a separate, less frequent decision about when to move on to the next part of the instruction. In the basket task, an empty grasp calls for a second reach for the soup. A successful delivery calls for a first reach for the sauce.

\begin{figure*}[t]
\centering
\includegraphics[width=\linewidth,alt={Appending the word can determines the next text prefix. After a lift command the can may be on the table or in the hand. New observations distinguish the outcomes.}]{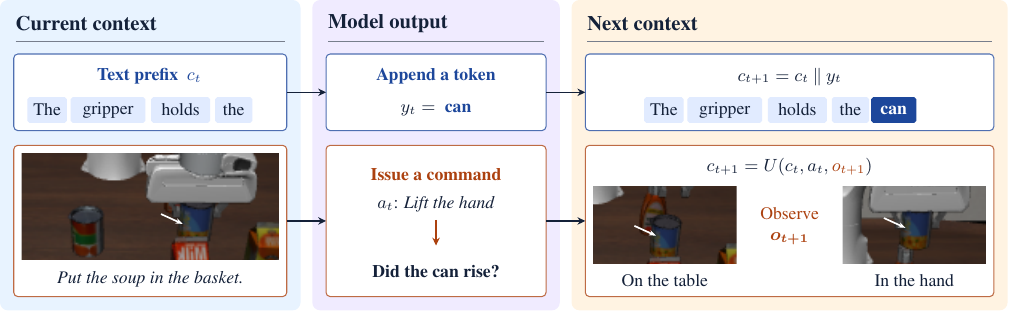}
\caption{\textbf{Who writes the next context?} The word \emph{can} completes the sentence. A lift command leaves the outcome open. The hand rises on both attempts in \cref{fig:can}. The robot must look again to see whether it still holds the can. The two views on the right come from different moments of the same episode.}
\label{fig:context}
\end{figure*}
\paragraph{Two reasons to reach again.}
Watch the hand descend toward the table after a lift. If the soup is back on the table, a second reach may rescue the first goal. If the soup is safely in the basket, a nearly identical movement may begin the second. To tell the two apart, we have to follow the object as well as the hand.

We compare ERIO with \pii{}, DM0.5 and MolmoAct2 on four matched evaluations (\cref{tab:main}). We test the policies in held-out scenes, combine familiar goals in new ways, extend the instruction across several placements and intervene while the hand is moving. The most revealing comparison turns on when we look. Across 605 trials with an intervention scheduled during movement, \pii{} reaches the goal more often. Nine simulation ticks later, ERIO has more successes. Neither policy has issued another correction. The difference lies in what the last movement set in motion.

\section{Acting as Next-Token Prediction}
\label{sec:token}

\paragraph{What is a token for a hand?}
The seven numbers that describe a robot command can be written one at a time. Between the third and fourth numbers the hand has learned nothing new about the cup. The informative boundary comes when the command acts on the world. Only then can the robot see whether the cup moved with the hand, slipped between the fingers or stayed where it was.

Gato shows how a single sequence model can generate words or motor commands \citep{gato}. GR-1 takes the analogy a step further. Its causal Transformer learns to anticipate a future image alongside the action \citep{grone}. For the hand closing on the cup, the most interesting moment comes when that future arrives. The hand has risen as expected. The cup has stayed put. Which parts of the previous context should survive this observation?

Let $c_t$ denote the context from which a model makes a decision. In ordinary text generation, appending a token $y_t$ determines the next text. In manipulation, a command $a_t$ leaves a question for the next observation $o_{t+1}$ to answer (\cref{fig:context}).
In ERIO, $U$ replaces the camera views, updates a short history of the body and carries forward the current clause, the policy's latest estimates and its outstanding predictions. The physical world itself carries part of this context forward. A bowl put down ten seconds ago can be found again by looking at the table.

\paragraph{The cost of committing early.}
A good prediction of the next several movements can improve the first one. To lift a full cup without spilling, the hand must already approach at an angle from which it can lift cleanly. The same prediction can become a liability if a second hand moves the cup. Several commands that fit together beautifully can carry the fingers to an empty spot. Receding-horizon control already lets a policy predict farther than it executes \citep{chi2023diffusion}. Even a robot that looks again after every command faces a further choice. How long should a prediction made before the cup moved still influence the hand?

\begin{figure*}[t]
\centering
\includegraphics[width=\linewidth,alt={Five views of a grasp show the object map shifting with the ketchup bottle after displacement while the destination map stays on the basket.}]{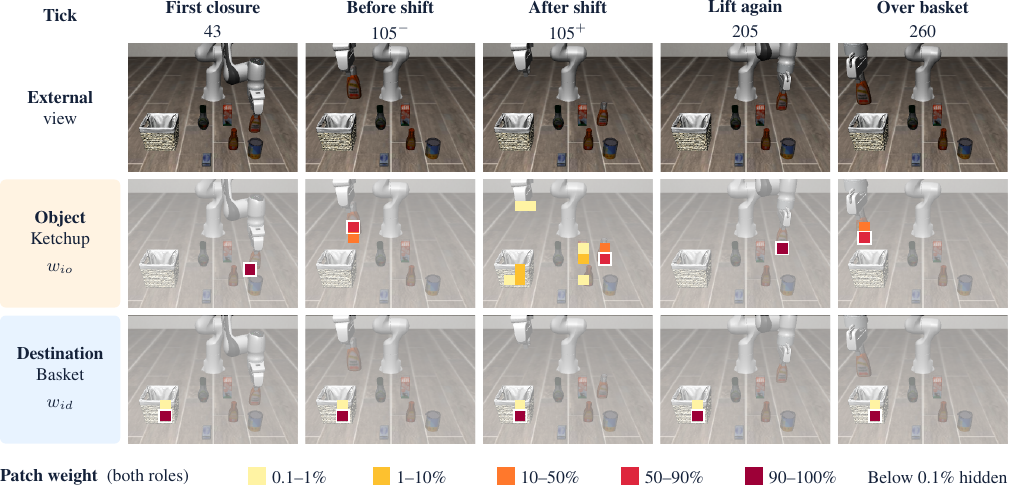}
\caption{\textbf{The object map follows the bottle while the destination map stays on the basket.} Each colored square shows the weight of one patch in the motor readout (\cref{eq:pool}). Columns two and three straddle the displacement at tick 105, with no intervening command. The maps use a common scale and the policy's camera orientation, horizontally reversed relative to the spectator view in \cref{fig:events}. We recomputed the maps with the evaluation checkpoint on replayed frames.}
\label{fig:maps}
\end{figure*}
\paragraph{Why looking again is only the beginning.}
Suppose that two robots see the same image and read the same clause. One has just attempted a pickup. The other is still approaching. Their next actions may reasonably differ. We would like both to have access to the same visual answer to the question \emph{Where is the cup now?} If a strong expectation of a lift can move the apparent location of the cup, a new observation may do little to dislodge a mistaken plan.

This thought experiment gives us a concrete architectural constraint. Change the record of the arm's motion while holding the views and the active words fixed. The action should be free to change. The two spatial maps should remain exactly the same.
\section{ERIO's Sensorimotor Transformer}
\label{sec:arch}

Suppose a robot has reached the edge of a bowl. The image alone may leave two possibilities open. The fingers could be resting against the rim, or they could already have a secure grip. The distinction matters to the next command. Yet both grips are consistent with exactly the same location of the bowl. ERIO gives these two judgments different access to the state of the body within a single Sensorimotor Transformer (SMT).

\subsection{What the robot sees and what it remembers}

Up close, the rim can fill the wrist image and hide the plate where the bowl belongs. The external camera keeps both in sight. A shared DINOv2-L \citep{oquab2023dinov2} encodes the two $224\times224$ images. We average neighboring wrist patches and retain the full external grid for localization (\cref{fig:network}). Attention lets each external patch draw on the wrist view.

The robot receives the full instruction. An external Qwen3-VL-32B-Instruct parser \citep{qwenvl} converts the written request into a cached sequence of clauses. A frozen Qwen2.5-0.5B encoder \citep{qwen2025} represents the active text. When the language filter withholds an individual clause, the policy receives the full canonical plan instead. Decomposition gives the policy an order in which to approach the objects. Only the unfolding interaction can tell it when to turn to the next one.

The fingers can close to the same width around a thin object or empty air. Force at each fingertip helps distinguish the two, but contact with the table can also produce resistance. The policy can read the onset of force alongside the changing aperture and the view between the fingers. FARM predicts how much force to apply \citep{farm}. Here force is sensed and the gripper command is binary.

A single feedback token carries the previous phase estimate from the action query $q$ and the object and destination positions from the grounding query $g$. A prediction of transport can thus arrive alongside evidence that the fingers have lost contact.

\subsection{One Transformer with a directional constraint}

Perception and control share one set of weights in each of the sixteen SMT layers (\cref{fig:network}). Control tokens read both groups. Perception tokens read only their own group. Each layer operates on 368 positions with width 768 and twelve attention heads.

A causal mask keeps a prediction from seeing the future. Here the body measurements are already available. We restrict which tokens can read them. With weights fixed, let $v$ denote the current images and active text. For any two choices $b,b'$ of body history and feedback, the perception features satisfy
\begin{equation}
 H^\ell_{\PP}(v,b)=H^\ell_{\PP}(v,b')\qquad\text{for }\ell=1,\ldots,16.
 \label{eq:split}
\end{equation}
At the input, the perceptual tokens contain no body history or feedback. In each layer, perceptual queries read only tokens that already satisfy this identity. Tokenwise normalization, residual connections and feed-forward layers preserve it all the way to both spatial maps.

During learning, the action loss can still train the visual features the hand reads. The robot can learn from a thousand past grasps which parts of a rim matter without letting the motion of this particular grasp dictate where the rim appears.

Across ticks, the past can still change both maps. An action moves the camera, and a completion estimate can change the active words. Within a tick, the controller can use memory to act through an occlusion while perception retains an independent reading of the visible evidence.

\subsection{Grounding both ends of an action}
\label{sec:ground}

When a robot puts a bowl on a plate, the bowl initially determines where the fingers converge. During transport the plate increasingly determines the direction of travel. At release both matter. We preserve these two roles through the final motor readout. A learned head assigns a score $s_{ir}$ to each external patch $i$ for each role $r$, the object ($o$) or its destination ($d$). We use the same scores twice.
\begin{equation}
\begin{aligned}
 w_{ir}&=\operatorname{softmax}_i(s_{ir}),\\
 z_r&=\sum_i w_{ir}h_i,\qquad
 P_r(B)=\sum_{i\in B}w_{ir}.
\end{aligned}
\label{eq:pool}
\end{equation}
Here $h_i$ is the patch feature. The motor readout uses the fine weighted feature $z_r$. A spatial training label supervises the probability $P_r(B)$ of a cell $B$ on an $8\times8$ grid, each cell covering four patches. Both maps are generated within the policy at every tick.

What happens to these two maps when the world changes just one of the roles? We replay a displacement at the edge of a basket and query the evaluation checkpoint on either side of the change (\cref{fig:maps}). The instruction and hand pose stay fixed. The peak for the bottle moves seven columns across the image. The basket peak stays in the same column across all twelve sampled views. The distinction becomes especially clear as the hand returns. The bottle travels back across the table, while the place to put it has been in view all along.

Why give the hand a finer view than the label supplies? A cell might contain both the rim of a bowl and part of its hollow. Move a small amount of probability from one patch to the other. The cell probability stays exactly the same, but the feature reaching the hand changes in proportion to the difference between the two patch features. The action loss can therefore distinguish two places that are equally correct under the spatial label. The demonstration tells the robot which region to inspect and supplies a motor reason to prefer one detail within it.

The motor readout adds learned projections of $g$ and the two pooled features to $q$. The phase and advancement heads read $q$ before this addition. A placement decision can thus draw on the whole scene even when the next movement depends on a single edge.

\section{Two Timescales of Commitment}
\label{sec:clocks}

\subsection{Predict eight commands, execute one}

Each forecast specifies three translations, three rotations and a gripper command for each of the next eight ticks. RT-1 discretizes individual action dimensions \citep{rtone}. Behavior Transformer pairs a choice of motion cluster with a continuous offset \citep{bet}. We predict a bin for each arm component and refine it with a continuous offset. A broad choice such as moving left can thus accommodate a fine adjustment as the fingers approach a rim.

As in ACT \citep{zhao2023act}, predictions made at different times can vote on the same command (\cref{fig:network}, motor readout). We average decoded arm movements and gripper probabilities with weights proportional to $e^{-0.3j}$ for age $j$ in ticks, then choose the gripper state.

With a full buffer, the first observation after a displacement accounts for 28.5\% of the vote. Fresh predictions account for 49.6\% after two ticks and 65.3\% after three. The hand can begin correcting immediately while the old plan still carries most of the weight. The continued ascent in \cref{fig:can} could also reflect new predictions or arm dynamics.

\subsection{When should the present goal become the past?}

A movement can be revised a tick later. Retiring a clause has a more lasting consequence. The robot may lose the very description of the object it needs to retrieve. We therefore give the controller a separate decision about the life of the current goal.

The controller checks the advancement score every fourth tick, starting at tick one (\cref{fig:network}, bottom right). Two consecutive checks above 0.2 select the next clause, if one exists. The controller keeps the index outside the Transformer. The policy reads the active text. A new request resets the clause index while body history and forecasts persist.

The first forecast under the sauce clause inherits a wrist history shaped by the soup delivery. Up to seven forecasts made under the old clause can still influence the hand. Conversely, the object map can change while the old words are still active. We examine the order of these events in \cref{sec:goals}.

The hand can descend a second time, or a third, while pursuing the same clause. Once the controller advances, however, it has no operation for moving the index back. The cost of an early transition is one reason to teach the robot what a mistaken account of progress looks like.
\section{Learning to Act with an Imperfect History}
\label{sec:learning}

A demonstrator knows when the soup has reached the basket. A policy must decide that for itself. If every training example supplies the right words at exactly the right moment, the policy may never see the situation it creates by hesitating for a moment too long.

\paragraph{Where the examples come from.}
In LIBERO environments \citep{liu2023libero}, programmatic teachers use simulator state to demonstrate tasks and provide corrective actions in states reached by earlier policies \citep{ross2011dagger}. Short segments concentrate practice on individual operations such as grasping. Whole sequences show how to begin the next reach with the wrist still hovering over the previous destination. Splitting by parent trajectory leaves 25.80 million eligible training ticks and 1.37 million validation ticks.

The sampler allocates 60\% of its mass to newly generated data and 40\% to replay. Of the total, 15\% comes from earlier generated scenes, 5\% each from LIBERO-Spatial, Object and Goal, and 10\% from LIBERO-10. Familiar tasks let us change the world during a movement. We reserve separate scenes to study transfer.

\paragraph{Teaching the controller when to move on.}
Consider the first frame after the soup lands in the basket. If the words still name the soup, the controller should advance. If they already name the sauce, it should stay. The image and the demonstrated command can be identical in both examples. The label for advancement depends on whether the demonstrator has progressed beyond the clause the policy reads.

Ordinarily we supply the clause from the preceding tick. This can yield just one positive example at a boundary, even though the controller needs two checks to advance. We draw up to eight of every 64 examples near a transition. In the first sixteen ticks after a boundary, we retain the old clause with probability 0.30. In the eight ticks before a boundary, we show the next clause with probability 0.15 wherever we have not imposed a delay.

The demonstrated action stays fixed. With late words the hand can begin reaching for the sauce while the controller learns to advance. With early words the hand still finishes delivering the soup. The advancement label in the latter case is zero.

\paragraph{Learning to question an estimate.}
On half of the examples with shifted words, we also ask the model for its own preceding phase and scene estimates. We use valid predictions with gradients detached. We perturb, delay or withhold feedback, and on 30\% of examples repeat the latest body measurement throughout the history. The hand retains its pose but loses the evidence of how it arrived there.

\paragraph{Optimization.}
We train for 120,000 AdamW updates \citep{adamw} with batches of 64. After 500 warmup steps, the learning rate decays from $4\times10^{-4}$ to one tenth of its peak on a cosine schedule. The final two DINOv2 blocks and normalization layer use one tenth of the policy rate. The language encoder stays frozen. We supervise action bins and continuous offsets together with spatial grounding, scene coordinates, phase and clause advancement. All evaluations use the final checkpoint.
\section{Experiments}
\label{sec:experiments}

Move a cup before the robot enters the room and a single good look might suffice. Move it after the fingers close and the arm can carry on with a perfectly good lift while the cup stays on the table. The second experiment asks what becomes of a decision when the evidence for it changes.

A longer instruction poses the converse problem. Once the cup is safely in place, the hand must leave it there and take up the next goal. We study both demands with one checkpoint. We also vary the scene and the combination of goals to see how far the behavior carries beyond familiar arrangements.

\subsection{Matched trials and comparison systems}

We compare ERIO with \pii{} \citep{intelligence2025pi05}, DM0.5 \citep{dm} and MolmoAct2 \citep{molmo} in simulation. Each receives the full request. ERIO decomposes it internally and predicts when to advance. The simulator supplies no policy with a signal to switch clauses. We compare complete systems with their own training data, sensors and execution schedules. In particular, ERIO receives two additional fingertip force readings, and the policies query their networks at different rates.

\begin{table*}[t]
\caption{\textbf{Four evaluations on 1,902 matched episodes per policy.} We report task success for unseen compositions and scenes, mean ordered progress for long instructions, and sustained success across all perturbation schedules, including controls.}
\label{tab:main}
\centering
\definecolor{eriored}{HTML}{C33336}
\setlength{\tabcolsep}{4pt}
\renewcommand{\arraystretch}{1.36}
\begin{tabular*}{\linewidth}{@{\extracolsep{\fill}}lrrrrr@{}}
\toprule
Benchmark & Episodes & \tikz[remember picture,overlay]\coordinate (erioTop) at (0,0);\textbf{ERIO} & \pii{} & DM0.5 & MolmoAct2\\
\midrule
Unseen task compositions & 350 & \textbf{5.7\%} & 0.3\% & 0.0\% & 0.3\%\\
Unseen scenes & 350 & \textbf{28.6\%} & 16.3\% & 16.9\% & 21.1\%\\
Long-horizon progress\textsuperscript{*} & 350 & \textbf{18.0\%} & 1.5\% & 1.3\% & 1.3\%\\
Perturbation robustness & 852 & \textbf{67.8\%}\tikz[remember picture,overlay]\coordinate (erioBottom) at (0,0); & 58.7\% & 60.7\% & 57.7\%\\
\bottomrule
\end{tabular*}%
\begin{tikzpicture}[remember picture,overlay]
\draw[eriored,line width=0.95pt,rounded corners=2.4pt]
  ([xshift=-9pt,yshift=11.25pt]erioTop) rectangle ([xshift=8pt,yshift=-4.5pt]erioBottom);
\end{tikzpicture}
\par\smallskip
\raggedright\small
\textsuperscript{*}Progress is the mean fraction of goals completed in order per episode. Completing the first two of four goals earns 50\% progress.
\end{table*}
\paragraph{What the parameter count includes.}
The 119.43M decision parameters include 113.41M in the sixteen Transformer blocks. We also fine-tune 25.20M visual parameters, giving 144.63M trainable parameters. Including the full vision and text encoders (304M and 494M) brings the policy to 918M, about 27\% of the 3.35B we count for \pii{}. We count its shared language embedding once and exclude the action expert's unused 263M vocabulary head. This comparison covers control after parsing. Preparing ERIO's instructions also requires a separate 32B vision-language model, which reverses the size comparison when included.

\paragraph{Which trials are comparable?}
All four policies face the same 1,902 assignments (\cref{tab:main}). For each of three suites we fixed 350 starts by hashing task and start identifiers before scoring. For generated chains we match task, instruction, initialization digest, seed and budget. For scene transfer we match the official task and episode identifiers and verify the instruction. No independent full-state digest is available for that suite. The remaining 852 assignments specify perturbation schedules.

\paragraph{Uncertainty across tasks.}
Several starts can test much the same skill in the same scene. We therefore resample whole tasks in 10,000 paired bootstrap replicates, keeping all starts and schedules of each sampled task together. We recompute the difference in trial means and report pointwise 95\% percentile intervals in percentage points for rates and in goals for prefix length. These intervals measure variation across tasks at fixed checkpoints. Stage, deadline and continuation analyses are exploratory, without adjustment for multiple comparisons.

\subsection{Intervening while the robot acts}

Each of forty standard LIBERO tasks contributes its first episode under the schedules available for that task. All forty initial instructions occur in training. This lets us ask how a policy responds when the world changes during a familiar activity. We match initialization and physical state digests, events, random seeds and time budgets. There are 167 reset conditions, 80 distractor controls and 605 interventions scheduled during movement. The simulator can move the target or destination, push the arm, add or remove another object, or change the instruction.

A post-lift displacement poses a difficulty for comparison. A policy that never lifts the object never experiences the displacement. LIBERO-MAX branches one approach at a pre-grasp trigger \citep{libmax}. We instead pair the policies at the start and let each make its own approach. The same physical event can then occur at different times and hand poses. We keep every assigned trial in the main comparison, including those in which the trigger never fires. We also report pairs in which both robots experience the event. This second comparison describes the trajectories that reached the trigger and cannot isolate the causal effect of the event.

Another reach takes time. The protocol adds 100 ticks to the original limits of 220, 280, 300 and 520 ticks for Spatial, Object, Goal and LIBERO-10, respectively. We also apply the original deadlines to the same records using the time of the first hit.

\paragraph{Reaching a goal and leaving it intact.}
A soup can may cross the rim of a basket with enough momentum to bounce out. We record a \emph{hit} when the simulator first recognizes all active goals together. For the next nine ticks we command zero arm motion and repeat the last gripper command. \emph{Sustained success} requires the goals to hold for all ten ticks including the hit. With no further corrections, the fate of the can depends on the state the robot has left behind.

\begin{figure*}[t]
\centering
\includegraphics[width=\linewidth,alt={Two robots begin to lift a bottle. After displacement ERIO picks it up again and delivers it. The other robot leaves the bottle on the table.}]{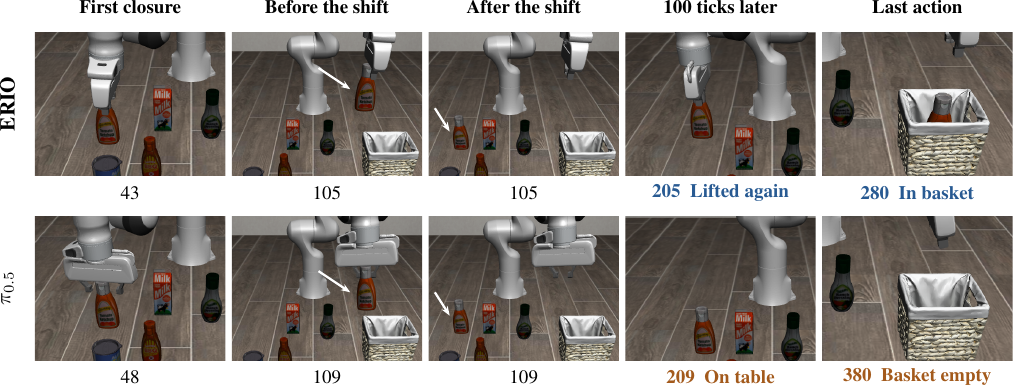}
\caption{\textbf{The basket stays put. The bottle moves.} Both robots lift the ketchup bottle from the same start. Just before placement the simulator moves it to the same spot on the table in both trials (arrows). Only ERIO lifts it again. The last column shows the basket. Crops match within columns. Numbers give control ticks. Both replays reproduce logged hand and bottle positions to within 1\,mm.}
\label{fig:events}
\end{figure*}
\subsection{Carrying an instruction across goals}

In CALVIN, the score counts how many tasks a robot completes in succession \citep{calvin}. In the GR-1 evaluation, each success brings a new instruction \citep[Appendix~A.2]{grone}. Here the robot receives the whole request at the outset. The evaluator watches for each goal without announcing its completion.

We use feasibility-screened starts for two sets of generated instructions. The shorter set spans forty tasks with two to four goals and allows 1,750 ticks. The longer set spans 221 tasks and allows 2,460, 2,960 or 3,460 ticks for four, five or six goals. We draw 350 starts from the 400 eligible short starts and 350 from the 814 eligible long starts.

For each goal we record the first tick of its first ten-tick hold. The ordered prefix $K$ counts the goals before the first missing hold or reversal of these times. Ties are allowed. Full success also requires task completion and all goals still in force to hold at the end of the scoring window. In a request to open a drawer, put an item inside and close it, closing the drawer supersedes the earlier requirement to leave it open.

After inspecting partial long-chain results we added two descriptive measures. Prefix length counts how many goals the robot sustains in order. Mean ordered progress averages $K/n$ over trials with $n$ requested goals, giving each trial equal weight. Completing the first two goals earns half credit on a four-goal request and one third on a six-goal request.

\subsection{Transferring to another scene}

We use a designated set of 28 LIBERO-90 tasks in held-out scenes. The pool contains fifty episode identifiers per task, giving 1,400 candidate starts. The 350 matched trials use the environment's task success signal and a 400-tick cap. Familiar actions and instruction wording can recur. This split tests operation in a different scene, without requiring every word or manipulation skill to be new.
\section{When the World Changes Its Part}
\label{sec:results}

\subsection{The physical consequences of a movement}

On the 605 trials with a change scheduled during movement, the choice of when to stop the clock reverses the ranking. At the first hit, \pii{} leads ERIO by sixteen successes. Nine ticks later, ERIO leads by 49. What changed while neither robot could correct its movement?

ERIO loses 30 of its 423 hits during the hold. \pii{} loses 95 of its 439. Consider two releases over a basket. The fingers let go at different heights and the cans begin to fall at different speeds. Both cans cross the rim. Only one comes to rest inside. In that short interval the world reveals something about the movement that the first hit could not tell us.

The distinction survives a closer match. Both robots actually experience the intervention on 537 starts, and both reach the goal momentarily on 322 of them. Even on those 322 shared hits, ERIO leaves the goal intact 300 times and \pii{} 254 times, a difference of 14.3 percentage points $[6.4,22.8]$. Across all 537 shared exposures the difference is 9.7 points $[2.7,16.9]$.

\paragraph{Where the difference arises.}
Moving the target and pushing the arm together account for 32 of the 49 net successes. The gains also vary by task. Spatial tasks alone contribute 33, with ERIO ahead on eight of ten tasks. On LIBERO-10 the two policies finish close together, with 81 successes for ERIO and 83 for \pii{} in 141 trials. The soup episode in \cref{fig:can} comes from this last suite. To understand what a second reach contributes, we can compare trials in which both robots have already demonstrated that they can lift the right object.

\subsection{Recovery after successful contact}

By the time the ketchup bottle moves in \cref{fig:events}, both robots have already found it, closed their fingers around it and lifted it. The simulator returns the bottle to the same spot on the table in both trials. The instruction still holds. The basket is still in view. Only the movement that would satisfy the instruction has changed.

Read \cref{fig:maps,fig:events} together. The camera records the bottle just before and just after it moves. The robot issues no command between these frames. The peak for the bottle has already shifted across the image, while the peak for the basket stays in place. The hand, still near the basket, now has to travel away from the very place where the bottle belongs. ERIO closes its fingers a second time and delivers the bottle. In the paired trial \pii{} reaches the deadline without a second close command.

\begin{table}[t]
\caption{\textbf{Sustained success by displacement stage.} The first group includes all scheduled episodes. The second includes only pairs in which both robots experienced the displacement.}
\label{tab:stages}
\centering\footnotesize\setlength{\tabcolsep}{1.4pt}\renewcommand{\arraystretch}{1.22}
\begin{tabular*}{\linewidth}{@{\extracolsep{\fill}}lrrrrrr@{}}
\toprule
&\multicolumn{3}{c}{All scheduled}&\multicolumn{3}{c}{Both exposed}\\
\cmidrule(lr){2-4}\cmidrule(lr){5-7}
Stage & $n$ & ERIO & \pii{} & $n$ & ERIO & \pii{}\\
\midrule
Before grasp & 38 & \textbf{60.5\%} & 44.7\% & 38 & \textbf{60.5\%} & 44.7\%\\
After lift & 38 & \textbf{55.3\%} & 39.5\% & 31 & \textbf{61.3\%} & 38.7\%\\
Near placement & 38 & \textbf{39.5\%} & 23.7\% & 31 & \textbf{41.9\%} & 19.4\%\\
\midrule
All stages & 114 & \textbf{51.8\%} & 36.0\% & 100 & \textbf{55.0\%} & 35.0\%\\
\bottomrule
\end{tabular*}
\end{table}

A displacement before grasp changes where the hand must go. A displacement after grasp also undoes something it has already achieved. Both policies encounter this second kind of displacement on 62 starts across 31 tasks (\cref{tab:stages}). ERIO recovers on 32 and \pii{} on 18, a difference of 22.6 points $[9.7,35.5]$. Including all 76 starts assigned to these stages gives 36 successes against 24. The hardest moment for both policies is just before placement. Among pairs displaced then, ERIO succeeds on 41.9\% and \pii{} on 19.4\%.

A second reach takes time. Across the 100 pairs displaced at any of the three stages, ERIO and \pii{} finish 43 and 33 trials by the original deadline. The extra 100 ticks add twelve successes for ERIO and two for \pii{}. Half the final gap of 20 points $[6.4,33.3]$ emerges in that extra time. Across all 605 scheduled interventions the original-deadline margin is 5.1 points $[-1.9,12.1]$. Measuring response speed would require timing the first correction, including inference.

\paragraph{Recovery across policies.}
Across 114 scheduled target displacements, ERIO succeeds on 51.8\%, compared with 36.0\% for \pii{}, 34.2\% for DM0.5 and 35.1\% for MolmoAct2. The paired advantages are 15.8 points $[2.6,28.9]$, 17.5 $[4.4,30.7]$ and 16.7 $[4.4,28.9]$, respectively.

Changing the request presents a different challenge. A second reach for the original object may now be a mistake. On the 68 scheduled instruction changes, ERIO and \pii{} succeed only 15 and 13 times.

Across the 605 trials with a change scheduled during movement, ERIO sustains success in 65.0\%, against 56.9\% for \pii{}, 57.5\% for DM0.5 and 55.0\% for MolmoAct2. The task-level intervals for the margins over \pii{} and MolmoAct2 exclude zero, at $[1.2,15.1]$ and $[1.2,19.0]$ points. The margin over DM0.5 is less certain at $+7.4$ points $[-1.9,17.2]$.

Including resets and distractor controls brings ERIO to 67.8\% across 852 schedules (\cref{tab:main}). Its margins over \pii{} and MolmoAct2 are 9.2 points $[2.1,16.2]$ and 10.1 points $[1.3,19.0]$. For DM0.5 the interval again spans zero ($+7.2$ points, $[-2.1,16.9]$).

\section{From One Stable Goal to the Next}
\label{sec:goals}

A second reach for the soup serves the same goal as the first. Once the soup is safely in the basket, the robot has to leave it there and turn to the sauce. When does that change first become visible?

\paragraph{The spatial readout changes before the words do.}
At decision 186 in the replay of \cref{fig:can}, the active clause still names the soup. In a single tick the weight on a patch at the sauce rises from 1.7\% to 93.0\% and stays at least that high through decision 193. The destination peak remains on the basket. The advancement score is still below threshold at the shift and exceeds 0.99 one tick later. The controller checks at decisions 189 and 193. Only at decision 194 does the policy first read the sauce clause.

We can hold that scene still and change the words. At decision 193 we keep both camera views, body history and feedback fixed. With the soup clause, the sauce patch receives 97.9\% of the object weight. With the sauce clause, it receives 96.1\%. Yet the score for retiring the clause falls from 0.9993 to 0.0004. At the start of the same episode either clause leaves the peak on the soup and both scores low. At the boundary, the words change the policy's judgment of what remains to be done while scarcely moving the spatial peak.

\subsection{Beyond the first goal}

On the shorter unseen compositions, ERIO sustains the first goal on 168 of 350 starts and the first two on 86. Across the three baselines the corresponding second-goal counts range from one to three. ERIO reaches the second goal on 85 more starts than \pii{} across 28 of forty tasks, a difference of 24.3 points $[16.6,32.7]$. Only twenty ERIO trials satisfy the whole request. Eleven of those successes come from the 35 two-goal trials. The remaining 315 starts ask the robot to continue beyond this first transition.

\begin{figure}[t]
\centering
\includegraphics[width=\linewidth,alt={Of 350 starts ERIO reaches the first goal on 184 and the second on 80. The three baselines reach the first on 21 to 25 starts and none reach the second. ERIO reaches goals three through six on 25, 8, 2 and 0 starts respectively.}]{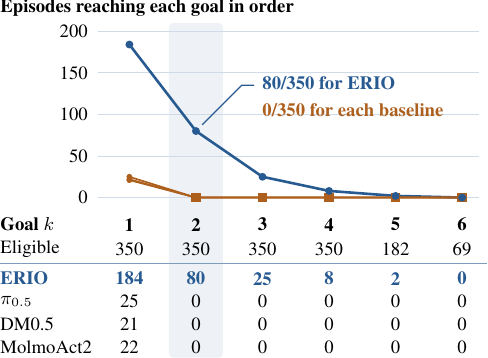}
\caption{\textbf{How far does the robot get?} Each point counts long instructions for which the robot sustains the first $k$ goals in order. An episode is eligible if it calls for at least $k$ goals. All three baseline curves coincide at zero from the second goal onward.}
\label{fig:prefix}
\end{figure}
Consider two unsuccessful trials. In one, the gripper stalls beside the first object. In the other, it delivers the last object and knocks an earlier one loose. Both count as failures. The ordered prefix records how far the hand got before the sequence broke.

The clearest separation on long instructions comes at the second goal (\cref{fig:prefix}). ERIO sustains the first two goals in order on 80 starts spanning 64 tasks. None of the three baselines does so. ERIO averages 0.85 consecutive goals against 0.07 for \pii{} and 0.06 for each of the other policies. The difference from \pii{} is 0.78 goals $[0.66,0.91]$.

Giving each instruction equal weight, ERIO completes \textbf{18.0\%} of the requested sequence in order. The estimates for four-, five- and six-goal requests range from 17.1\% to 18.9\%. The margins over \pii{}, DM0.5 and MolmoAct2 are respectively 16.5 points $[13.9,19.2]$, 16.7 $[14.1,19.4]$ and 16.7 $[14.2,19.2]$. Only two of 350 long instructions succeed in full, both with four goals. All three baselines finish zero. The interval for the 0.6-point difference includes zero.

\subsection{Finishing every step and still failing}

In one long trial ERIO places ketchup on a cabinet, a wine bottle on a stove, tomato sauce on a plate and cream cheese on a wine rack. By the time a black bowl has rested on the rack for ten ticks, the robot has achieved all five goals in order. At the deadline only the ketchup and tomato sauce are still in place. The ordered count remembers each achievement even after the scene no longer does.

Four shorter trials also reach $K=n$ and fail the final check. Most chains break earlier. Of the 184 long trials with a stable first goal, 101 never sustain the second for ten ticks and three reach it out of order. A missing hold leaves open whether the robot chose the wrong movement, tried the right one unsuccessfully or never turned to the second goal.

\subsection{From completion to continuation}

A robot that succeeds more often at the first goal earns more chances to attempt the second. How much of the difference persists when both policies get that chance? ERIO and \pii{} both sustain the first goal on just 24 starts. ERIO continues to the second on three of those starts and \pii{} on none.

An earlier ERIO policy permits a closer comparison. On 163 matched starts, the current policy sustains the first goal 86 times and its predecessor 44 times. Of the 38 starts where both succeed, the current policy carries seventeen through the second goal and its predecessor five. Fourteen pairs favor the current policy and two favor the earlier one, a gap of 31.6 points $[14.6,50.0]$.

Both grippers may have put the bowl on the plate. One may have withdrawn toward the next object while the other is still caught against the rim. Even a perfect signal to advance would leave them with different movements to make and different amounts of time. The comparison captures the entire passage between goals, including the physical state inherited from the first action.

\subsection{Generalization across scenes}

Moving a familiar operation to a held-out scene changes the evidence available from the very first observation. ERIO succeeds on 100 of 350 starts (\cref{tab:main}). Its paired advantage over \pii{} is 12.3 points $[0.6,25.2]$. The 7.4-point advantage over MolmoAct2 is less certain $[-7.9,22.6]$. On requests beginning with \emph{put}, ERIO succeeds on 45 of 117 starts and \pii{} on 23. On stacking, the ordering reverses to one against seven on 51 starts.

The earlier ERIO policy finishes 89 of the same 350 trials. Two opening tasks account for fourteen current successes and no earlier successes. On the other 327 starts the counts are 86 and 89. The contrast with continuation is instructive. Progress through a second goal appears across many chains, while the gain over the earlier policy in new scenes is concentrated in a small family of tasks.
\section{Related Work}

\paragraph{How long does a word last?}
A language model can propose a sequence of skills for putting away groceries and a value function can help select feasible ones \citep{saycan}. At a finer scale, RT-H uses language to describe movements within a skill \citep{belkhale2024rth}. ERIO asks a single clause to last through as many movements as its goal requires. A parser can decide at the outset that the soup comes before the sauce. How many times the hand must reach for the soup depends on what happens along the way.

\paragraph{The place of history in perception.}
BAKU combines overlapping forecasts. On LIBERO-90 its policy using the current observation alone matched the success rate of one trained with history and supervision at each step \citep[Table~3 and Appendix~A.3]{baku}. The value of history may depend on where it enters the computation \citep{state}. Octo separates observation tokens from readouts \citep{octo2024}. In $\pi_0$, vision-language tokens cannot attend to state or action tokens \citep{black2024pi0}. Focus Pooling uses state to guide visual aggregation \citep{focus}. ERIO lets the controller consult a previous location estimate while keeping it out of the weights that select visual features for the hand.

\paragraph{From a region to a grasp.}
Transporter Networks express manipulation as a spatial displacement \citep{transporter}. Object detections can tell a policy what to seek \citep{stone2023moo}, separate masks can identify both ends of a transfer \citep{robo}, and attention heads can learn specialized roles \citep{guided}. In ERIO each role map receives two kinds of supervision. A spatial label rewards finding the bowl. The action loss can favor the rim over the hollow even where the label treats them alike.

\paragraph{The lifetime of a prediction.}
BID favors agreement across predictions \citep{liu2025bid}. Real-time chunking preserves commands already in flight \citep{black2025rtc}. A2C2 can correct a chunk at each control step \citep{a2c2}, and $\pi\mathrm{R}^2$ brings fresh proprioception into successive flow updates while visual features refresh asynchronously \citep{park2026reactive}. ERIO observes both views and the hand together at each simulation tick. A loss of contact can prompt a new movement immediately, while the same goal remains in force across many forecasts.

\paragraph{The passage between goals.}
PALM estimates progress within a skill \citep{palm}. StageGuard learns when to switch skills from a teacher's explanations \citep{stageguard}. SeqVLA predicts a continuation signal alongside actions. When the signal falls below threshold, the robot halts and returns home before taking up the next prompt \citep[Section~3.4]{seqvla}. ERIO changes the words with the hand still where the preceding movement left it. This makes the physical state at the transition part of learning to continue.

\paragraph{Changes during execution.}
A new layout tests whether the robot finds an object in an unfamiliar place \citep{zhou}. A moving target can demand continuous tracking \citep{dynamicvla}. A new request can change which object the hand should pursue \citep{jiang2026dtu}. In our post-lift trials the robot has already acquired the right object. The intervention undoes that achievement. A second reach for the same object is now evidence of persistence, whereas after a change of request it could mean the robot ignored the speaker.

\section{Discussion}

\subsection{What an empty hand tells us}

After a successful delivery, the hand ought to leave the object behind. After an unsuccessful lift, leaving it behind is the failure. The fingers can open to the same width in both cases. The meaning of that observation depends on where the object came to rest and what the robot was trying to do.

This is the reason for giving memory a precise place in ERIO. A controller that remembers the lift can interpret an unexpected loss of contact. A spatial readout that can look afresh at the table can locate the object where it landed. In the next command the robot can use both facts at once. It was lifting the bottle, and the bottle is on the table.

The bottle in \cref{fig:maps} makes this division visible. Its peak moves across the image while the basket peak remains in place. The controller still has a visual description of where the bottle belongs even as the hand goes back to retrieve it. The architectural guarantee is narrow and exact. At fixed images and words, changing body history cannot change the maps. Whether the hand uses a particular shift in a map to correct its course is a separate empirical question.

\paragraph{The timing of a decision.}
In the soup episode, eight ticks separate the shift toward the sauce from the first use of the sauce clause. Only one tick separates that shift from the first score above threshold. The other seven follow from when the controller checks the score and how long it waits for confirmation. A reader watching only the change of words might attribute the full interval to the time the model needed to decide.

The timing also matters for the interpretation of the spatial peak. During training, the words can lag behind a demonstration that has already begun the next reach. A familiar layout may also suggest a pickup order. The replay shows that the location receiving the most weight can change while the words stay fixed. It leaves open how flexibly the robot would respond to a different requested order.

\subsection{A goal is also a starting condition}

When the gripper releases a can, the can may still be falling. When the can comes to rest, the arm may still be in the way. An evaluator interested in delivery can stop at the first stable placement. A robot asked to fill a basket inherits every detail of that placement, including how much room remains for the next object and where the fingers must pass to let it go.

The nine ticks after a hit and the second goal of a chain give us two ways to study this inheritance. The first lets the world evolve with the policy silent. The second puts the hand back into the scene. In the five-goal trial, the robot reached every requested state in sequence and left only two intact. A sequence of individually successful actions can still yield a world that fails the request.

This distinction also shapes how we read a recovery. On LIBERO-MAX, success fell after an intervention at all eighteen tested combinations of policy and query interval \citep[Appendix~G]{libmax}. In our trials, half the margin on shared target displacements appears in the extra time allowed for a return. The soup can illustrates why the distinction matters. Four ticks after the can returns to the table, the hand is five centimeters higher than it was at displacement. During those ticks a fresh forecast still competes with forecasts made while the can was in the hand. Both sets of forecasts act through an arm already in motion. The observed path alone cannot tell us how much delay each contributed.

A robot may take a long route back and still place the object securely. How soon the hand turns, how reliably it returns and what remains after it leaves describe different properties of a closed loop.

\section{Limitations}

All evaluations use simulation. Changes to object state are controlled interventions, and returning a can to a table does not reproduce the mechanics of an accidental slip. The additional fingertip measurements are simulator-derived. Their usefulness under sensor noise and real communication delays remains unknown. Synchronous ticks measure how many decisions a policy can use. Timing in seconds also requires measuring inference latency.

\section{Conclusion}

A hand on its way back to the table can be doing exactly what it intended all along. ERIO gives a robot a way to preserve that intention while revising the movement at every observation. Within one Sensorimotor Transformer, the hand can draw on the history of a grasp and the spatial maps can take their bearings from what is visible now. The decision to advance waits for evidence that the present goal has run its course.

The clearest evidence comes when the world undoes a successful grasp. The hand can return for the object and still deliver it. A longer instruction asks more. Each delivery must leave the world ready for what comes next, and the next movement must preserve what has already been achieved.

The appeal of next-token prediction is that a small, repeated computation can build something much larger than a single decision. For a robot, every repetition has an additional privilege. It can discover what actually happened. An architecture for embodied intelligence should give that evidence a say in the very next action.

\section*{Impact Statement}
A robot reaching again for a displaced object could surprise a nearby person. Our evaluation does not test safe clearance, contact forces or when a retry is safe. Deployment requires independent safeguards and a reliable way to interrupt the robot.
\ifdefined\flushcolsend\flushcolsend\fi
\clearpage
\ifdefined\raggedcolsend\raggedcolsend\fi
\normalsize
\setlength{\bibsep}{5.5pt plus 0.5pt minus 0.3pt}
{\raggedright

\par}
\ifdefined\flushcolsend\flushcolsend\fi
\end{document}